\documentclass[letterpaper]{article} 
\usepackage{aaai2027}  
\usepackage[hyphens]{url}  
\usepackage{graphicx} 
\usepackage{natbib}  
\usepackage{caption} 
\usepackage{algorithm}
\usepackage{algorithmic}

\usepackage{newfloat}
\usepackage{listings}
\DeclareCaptionStyle{ruled}{labelfont=normalfont,labelsep=colon,strut=off} 
\floatstyle{ruled}
\newfloat{listing}{tb}{lst}{}
\floatname{listing}{Listing}

\usepackage{booktabs}

\usepackage{amssymb}
\usepackage{amsthm}
\usepackage{bm}
\usepackage{xcolor}
\usepackage{varwidth}

\usepackage{booktabs}
\usepackage{multirow}

\usepackage{xcolor}
\usepackage{soul}
\usepackage{amsthm}
\usepackage{amsmath} 

\usepackage{graphicx}
\usepackage[caption=false,font=footnotesize]{subfig}

\newtheorem{theorem}{Theorem}

\theoremstyle{definition}

\theoremstyle{remark}

\newcommand{\eat}[1]{}
\newcommand{\etal}{{\em et al.~}}
\newcommand{\eg}{{\em e.g.,~}}
\newcommand{\ie}{{\em i.e.,~}}

\title{Generalized Graph Structure Learning}

\author{
    Jiayang Su\textsuperscript{\rm 1},
    Mengmeng Zhan\textsuperscript{\rm 1},
    Tao Tong\textsuperscript{\rm 2},
    Jiangzhang Gan\textsuperscript{\rm 3}\protect\thanks{Corresponding authors: Jincheng Huang and Jiangzhang Gan.},
    Jincheng Huang\textsuperscript{\rm 4}\protect\footnotemark[1]
}

\affiliations{
    \textsuperscript{\rm 1}Hainan University,
    \textsuperscript{\rm 2}Guangxi Normal University,\\
    \textsuperscript{\rm 3}City University of Hong Kong,
    \textsuperscript{\rm 4}Singapore Management University,\\
    sujiayang2000@gmail.com,
    memos.zhan@gmail.com,
    tongqtao@gmail.com,
    ganjzgxnu@163.com,
    huangjc0429@gmail.com
}

\begin{document}

\maketitle

\begin{abstract}
Self-supervised graph structure learning has gained significant attention due to its ability to uncover latent relationships among the nodes in the graph structures. However, most of them ignore the generalization ability for graph representation learning,  and thus producing representations to fit the training objective well but to unseen data bad. Besides, existing graph fusion strategies usually ignore the node  diversity by treating different graph structures as equally important for all nodes.
In this paper, we propose a new self-supervised multi-graph structure learning method to address the above issues.
To do this, we improve the generalization ability of representation learning through two sequential modules. First, we randomly mask elements in the original feature matrix to generate multiple feature matrices. We then conduct multiple graph structure learning to recover the masked elements, aiming at learning the randomness among nodes. We further prove our method achieves the generalization ability. Given multiple representations for every node, we investigate a fusion generalization module to fuse them for achieving the generalization ability again as well as to consider the node diversity. 
Finally, we investigate a graph contrastive learning to improve the effectiveness of representation learning. Experimental results on benchmark datasets demonstrate the effectiveness of our proposed method, compared to SOTA methods. The code is released at: \url{https://github.com/SUDERS/DGSF}
\end{abstract}


\section{Introduction}
Graph Neural Networks (GNNs) have become one of popularly universal paradigms for processing non-Euclidean data \cite{wu2020comprehensive,fang2022structure,ChenTFTL27}, and have been widely adopted in traffic flow prediction \cite{yu2017spatio}, citation networks \cite{kipf2017semisupervised}, and recommendation systems \cite{ying2018graph}. Despite their empirical success, the powerful representation ability of GNNs critically relies on high-quality graph structures \cite{jin2020graph}. However, this assumption of the high-quality graph structure is often violated in practice, as real-world graphs are noisy or incomplete. As a result, Graph Structure Learning (GSL) has been widely designed to simultaneously improve the quality of the graph structure and conduct representation learning, to explore the above issue.

Existing GSL methods can be broadly categorized into two paradigms, namely single-graph structure learning (SGSL) methods and multi-graph structure learning (MGSL) methods. 
SGSL aims to learn or refine a single optimized graph structure for representation learning, including similarity-based methods \cite{jin2020graph,huang2023revisiting} and transformer-based methods \cite{wu2022nodeformer,zhuorethinking}. However, a single  topology only captures a part of the relationships among nodes, struggling to conduct robust representation learning \cite{tosh2021contrastive,jin2020graph}. To alleviate this limitation, MGSL methods first generate multiple graph structures from the original graph, and then adopt a multi-graph structure learning manner to capture comprehensive relationships among nodes. For example,  Gan \etal proposed to construct multiple local graph structures and a global structure to capture relationships at different neighborhood scales \cite{gan2022multigraph}.  Shen \etal designed two complementary graph structures, \ie a homophilic graph and a heterophilic graph, to model different types of node relationships \cite{shen2025heterophily}.
Obviously, MGSL methods are available to capture more information than SGSL methods, so they are attracting a number of interests. However, previous MGSL methods still have limitations to be addressed.

\begin{figure*}[!t]
  \centering
\includegraphics[width=\linewidth]{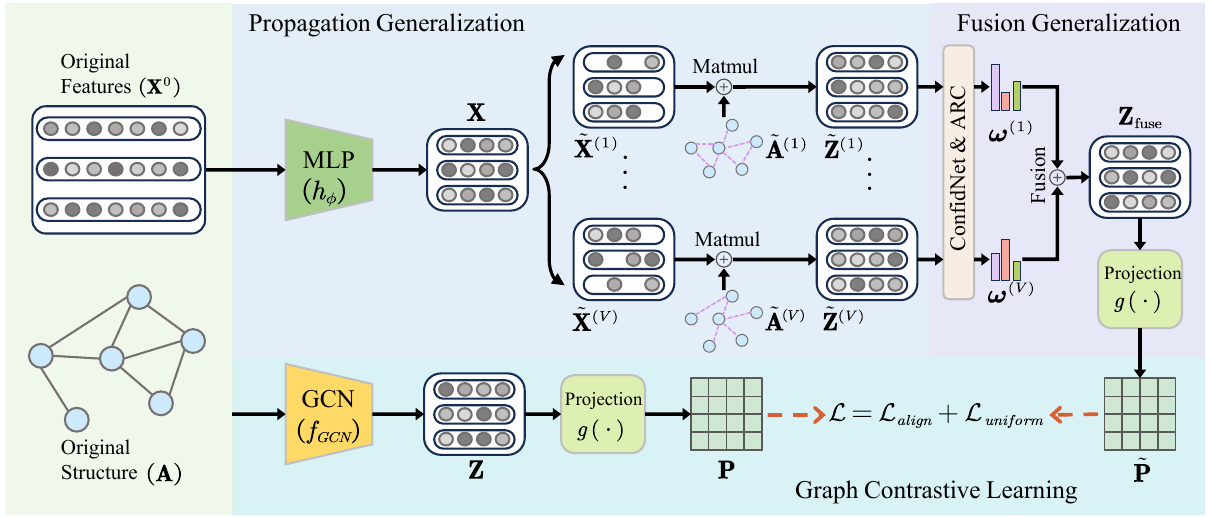}
  \caption{The flowchart of the proposed DGSF including three modules, \ie the propagation generalization, the fusion generalization, and the graph contrastive learning. DGSF first learns an MLP encoder $h_\phi$ on the node features $\mathbf{X}^0$ and a GCN encoder $f_{GCN}$ on both the node features $\mathbf{X}^0$ and the original graph structure $\mathbf{A}$, respectively, to obtain $\mathbf{X}$ and $\mathbf{Z}$. The propagation generalization then randomly masks the same number of elements on $\mathbf{X}$ to generate $V$ feature matrices, \ie $\tilde{\mathbf{X}}^{(v)}$, $v = 1, ..., V$, which are used to learn 
  $\tilde{\mathbf{A}}^{(v)}$ (\ie $ \tilde{\mathbf{Z}}^{(v)} = \tilde{\mathbf{A}}^{(v)}\tilde{\mathbf{X}}^{(v)}$) by theoretically  approximating $\mathbf{X} = \tilde{\mathbf{A}}^{(v)}\tilde{\mathbf{X}}^{(v)}$. 
 The fusion generalization is designed to obtain a weight vector $\bm{\omega}^{(v)}$ for every graph structure, which is used to adaptively fuse  $\tilde{\mathbf{Z}}^{(v)}$ to obtain $\mathbf{Z}_{\text{fuse}}$. 
  Finally, the graph contrastive learning employs a shared projection head to map $\mathbf{Z}$ and $\mathbf{Z}_{\text{fuse}}$ into the latent space, respectively, to obtain their projected representations $\mathbf{P}$ and $\tilde{\mathbf{P}}$, which are used to conduct contrastive learning by an alignment loss $\mathcal{L}_{align}$ and a uniformity constraint loss $\mathcal{L}_{uniform}$.}  
  
  \label{fig:architecture}
\end{figure*}

First, previous MGSL methods construct multiple graph structures heuristically or task-specifically, lacking the generalization guaranteeing.
For example, the methods (\eg \cite{gan2022multigraph} and  \cite{shen2025heterophily}) construct multiple graph structures with different means to focus the quality of the current graph structure. As a result, they ignore  the generalization ability of representation learning,  easily suffering from the influence of either feature perturbations or distribution shifts to result in non-discriminative representations.

Second, existing MGSL methods fuse multiple representations by treating all nodes equivalently, without considering node diversity. Specially,  these MGSL methods fuse multiple representations through node-agnostic fusion strategies, such as concatenation, mean aggregation, or cross-attention-based fusion, by implicitly assuming that different graph structures contribute similarly to every node as well as all nodes are with equivalently importance. However, this assumption may not hold in real-world graphs, where nodes can exhibit diverse structural preferences and reliability patterns.

To address the above issues, in this paper, we investigate a new self-supervised MGSL method (namely \textbf{D}ynamic \textbf{G}raph \textbf{S}tructural \textbf{F}usion (DGSF)  in Figure \ref{fig:architecture}), involving three modules, \ie the propagation generalization, the fusion generalization, and the graph contrastive learning. 
Specifically, the propagation generalization module first randomly masks elements in the original feature matrix to generate multiple feature matrices, and then learns a graph structure for each masked matrix to conduct MGSL. The goal is to capture the randomness across nodes by the graph representation learning, and thus receiving the  generalization ability. We further conduct a complexity-based theoretical analysis to demonstrate that the proposed module achieves a favorable generalization bound. Hence, this module explores the first issue in previous methods.
The fusion generalization module adaptively fuses all representations from the first module by considering the node diversity. Hence, this module explores the first issue in previous methods again. 
Finally, the third module conducts graph contrastive learning to integrate the learned fused representation with the original graph representation, by an alignment constraint to capture the consistency between the two representations and a uniformity constraint to prevent dimensional collapse.

Compared to previous GSL methods, the main contributions of this paper are summarized as follows:

\begin{itemize}
    \item We propose to achieve the generalization ability for graph representation learning twice. However, we theoretically prove that they can really achieve the generalization ability, providing a theoretical foundation.

    \item The proposed method learns multiple complementary graph structures with linear computational complexity to  solve the issue in the single graph structure learning.

    \item We experimentally demonstrate the effectiveness and generalization ability of the proposed method on node classification across both homogeneous and heterogeneous graphs, and further evaluate its robustness under diverse distribution shifts.

\end{itemize}

\section{Related Work} \label{sec:related}

\subsection{Graph Self-Supervised Learning}

Graph Self-Supervised Learning (GSSL) addresses label scarcity by extracting supervisory signals from unlabeled graphs through pretext tasks. Existing methods mainly follow two paradigms: contrastive and generative learning.

Contrastive methods maximize agreement between correlated graph views. For homogeneous graphs, views are constructed through augmentations or diffusion \cite{zhu2020deep,zhu2021graph,hassani2020contrastive,TangLZHT25,gcformer,swapgt} or local-global mutual information maximization \cite{velivckovicdeep,peng2020graph}, with subsequent advances exploring redundancy reduction and decoupled objectives  \cite{bielak2022graph,zhang2022costa,xiao2022decoupled}. For heterogeneous graphs, methods align semantic views based on meta-paths or schemas  \cite{park2020unsupervised,jing2021hdmi,wang2021self,zhuo2024unified}, mine multiplex patterns  \cite{mo2023multiplex,wang2023heterogeneous}, and disentangle latent factors  \cite{mo2023disentangled}.

Generative methods learn graph representations by predicting or reconstructing contextual information. DeepWalk \cite{perozzi2014deepwalk} and metapath2vec \cite{dong2017metapath2vec} employ Skip-gram to capture random-walk contexts, while HGMAE \cite{tian2023heterogeneous} performs metapath-based edge reconstruction, attribute restoration, and positional prediction. Beyond masked reconstruction, IsoC-VGAE \cite{11088232} introduces higher-order isomorphic consistency into variational graph autoencoding, and FPGC \cite{xie2025one} leverages feature completion and cross augmentation for unsupervised graph clustering.

\subsection{Graph Structure Learning}

Graph Structure Learning (GSL) aims to refine or reconstruct graph topology to address noisy or missing edges and structural biases. Existing methods can be broadly divided into single-graph and multi-graph structure learning.

Single-graph methods learn a unified topology using structural priors, similarity-based edge reconnection, or homophily-based noise removal \cite{jin2020graph,jin2021node,huang2023revisiting,fang2026saga,fang2026graph,huang25x,fangsmall,chen2025denoising}. Transformer-based approaches enable adaptive structure learning through attention mechanisms \cite{yun2019graph} or efficient global interactions \cite{wu2022nodeformer,zhuo2025dualformer,zhu2024graph,cai2026moegad,cai2025sdm}. However, a unified topology may overlook complementary task-specific relations and node heterogeneity, potentially introducing structural biases that impair generalization \cite{tosh2021contrastive,cai2025agdiff}.

Multi-graph methods construct and integrate complementary topologies to capture diverse structural information. MGDGCN \cite{gan2022multigraph} combines KNN graphs with different neighborhood sizes, while $\text{M}^2$SGL \cite{wang2023multi} constructs views with different structural orders to capture local and long-range dependencies. InfoMGF \cite{shen2024beyond} refines multiple graph views through edge prediction while preserving shared and view-specific task-relevant information. More recently, LatGRL \cite{shen2025heterophily} explicitly separates homophilic and heterophilic latent graphs to model structural heterogeneity. 

\section{Methods}

\subsection{Motivation}
Given $\mathcal{G} = (\mathbf{A}, \mathbf{X})$, where $\mathbf{A}$ is the adjacency matrix (\ie the original graph structure) and $\mathbf{X} \in \mathbb{R}^{N \times d}$ is the node feature matrix , with $N$ nodes and $d$-dimensional features, traditional GSL methods aim to learn a single optimized graph structure to alleviate the negative effect of noise in $\mathbf{A}$.
However, a single learned topology may only reflect limited node relationships, making it insufficient for robust representation learning \cite{gan2022multigraph}. To address this limitation,
MGSL methods are designed to capture many kinds of relationships among nodes by learning multiple graph structures.
Specifically, the MGSL methods first generate multiple graph structures and then learn a representation for each graph structure, \ie multi-representation generation. After that, all representations are fused to generate the final representation of all nodes, \ie representation fusion.

However, neither the multi-representation generation nor the representation fusion explicitly considers generalization ability. In multi-representation generation, existing methods usually construct graphs based on heuristic criteria or task-oriented criteria, which may become unreliable under feature perturbations or distribution shifts. For example, the heuristic-driven method, MGDGCN \cite{gan2022multigraph} builds multiple local geometric graphs using KNN with different neighborhood sizes, making the learned structures sensitive to noisy or shifted node features. In contrast, the task-oriented method, LatGRL \cite{shen2025heterophily} constructs homophilic and heterophilic graphs structures based on predefined homophily/heterophily assumptions. However, such assumptions may not fit all nodes or local regions, making the constructed structures less reliable when the underlying structural patterns change.

In addition, existing fusion strategies often ignore node diversity for graph representation learning. 
For example, the strategies (\eg concatenation, mean aggregation, and attention-based fusion) often apply a shared or node-independent fusion rule to all nodes, implicitly assuming that different graph structures contribute equally to each node. 
This assumption may be inappropriate for MGSL, where different nodes may prefer different structural views and exhibit different reliability patterns. 
Moreover, the generalization behavior of such fusion strategies remains underexplored, making it unclear whether the fused representations can remain stable under perturbations or distribution shifts.

In this paper, we propose a propagation generalization in Section \ref{sec:propagaGeneral} for the multi-representation generation and a fusion generalization in Section \ref{sec:fuseGeneral} for representation fusion. In addition, we conduct a graph contrastive learning in Section \ref{sec:GCL} to align the fused representation with the original topological structures among nodes.

\subsection{Propagation Generalization} \label{sec:propagaGeneral}

Many MGSL methods focus on learning multiple graph structures from the original graph structure to obtain all kinds of relationships among nodes, but they do not take into account the generalization ability.
Garg \etal demonstrate that generalization ability is a key factor in determining whether graph structure learning can remain stable, as it directly influences the generalization gap between the optimized training objective and evaluation performance \cite{garg2020generalization}. Conversely, without rigorous generalization guarantees, MGSL models are prone to overfitting.
In this section, we take into account the generalization ability for the multi-representation generation.

Specifically, we first generate $v$ masked feature matrices $\tilde{\mathbf{X}}^{(v)}$ ($v = 1, ..., V$) by applying a random masking operator $\mathcal{M}$ to mask the same number of elements in the original feature matrix $\mathbf{X}$. Multiple masked views are used because each single mask only provides a partial and potentially biased observation of node features. Learning recovery-induced propagation structure from different masks encourages the model to capture complementary relationships and reduces its dependence on any particular random perturbation. 
For each mask feature matrix, we then propose to learn its new graph structure  $\tilde{\mathbf{A}}^{(v)}$, by theoretically approximating $\tilde{\mathbf{A}}^{(v)} \tilde{\mathbf{X}}^{(v)}$ to $\mathbf{X}$, \ie $\mathbf{X} = \tilde{\mathbf{A}}^{(v)} \tilde{\mathbf{X}}^{(v)}$.
To achieve such approximation, we propose to learn the graph structure $\tilde{\mathbf{A}}^{(v)}$ by minimizing the following objective function:
\begin{equation}
\label{eq:minJ}
    \min_{\tilde{\mathbf{A}}^{(v)}}  \| \mathbf{X} - \tilde{\mathbf{A}}^{(v)} \tilde{\mathbf{X}}^{(v)} \|_F^2 + \alpha\| \tilde{\mathbf{A}}^{(v)} \|_F^2 ,
\end{equation}
where $ \alpha $ is a nonnegative hyperparameter, and the second term in  Eq. \eqref{eq:minJ} is used to ensure the numerical stability and prevent the enhanced matrix $ \tilde{\mathbf{A}}^{(v)} $ from converging to a trivial solution.

Obviously, $ \tilde{\mathbf{A}}^{(v)} $ in Eq. \eqref{eq:minJ} holds the closed-form solution. That is, by setting the derivative of  Eq. \eqref{eq:minJ} with respect to $ \tilde{\mathbf{A}}^{(v)} $ as  zero, we obtain:
\begin{equation}
-2(\mathbf{X} - \tilde{\mathbf{A}}^{(v)} \tilde{\mathbf{X}}^{(v)})(\tilde{\mathbf{X}}^{(v)})^{\top} + 2\alpha\tilde{\mathbf{A}}^{(v)}  = 0,
\end{equation}
where ${\top}$ is the transpose operator. The closed-form solution of $ \tilde{\mathbf{A}}^{(v)}$ is:
\begin{equation}
\label{eq:cloA}
    \tilde{\mathbf{A}}^{(v)} = \mathbf{X} (\tilde{\mathbf{X}}^{(v)})^{\top} (\tilde{\mathbf{X}}^{(v)} (\tilde{\mathbf{X}}^{(v)})^{\top} + \alpha \mathbf{I}_{N})^{-1},
\end{equation}
where  $\mathbf{I}_{N}$ is the identity matrix. 

However, the closed-form solution of Eq. \eqref{eq:minJ} involves the inversion of an $ N \times N $ matrix, with the computational complexity of $ \mathcal{O}(N^3)$.
In this paper, we apply the Woodbury Identity in \cite{woodbury1950inverting} to approximate optimize Eq. \eqref{eq:minJ} with linear complexity. 

Given $\tilde{\mathbf{A}}^{(v)}$, we obtain the new representation matrix $ \tilde{\mathbf{Z}}^{(v)}$, \ie $ \tilde{\mathbf{Z}}^{(v)} = \tilde{\mathbf{A}}^{(v)} \tilde{\mathbf{X}}^{(v)} $, for the graph structure $\tilde{\mathbf{A}}^{(v)}$. After that, we further obtain the closed-form solution of $ \tilde{\mathbf{Z}}^{(v)}$ as follows:
\begin{equation}
\label{eq:woodZ}
    \tilde{\mathbf{Z}}^{(v)} = \mathbf{X} \left[(\tilde{\mathbf{X}}^{(v)})^{\top} \mathbf{B}\right],
\end{equation}
where $\mathbf{B} = \frac{1}{\alpha} \tilde{\mathbf{X}}^{(v)} \left[ \mathbf{I}_d - \frac{1}{\alpha} \left( \mathbf{I}_d + \frac{1}{\alpha}\mathbf{Q} \right)^{-1} \mathbf{Q} \right]$ and $\mathbf{Q} = (\tilde{\mathbf{X}}^{(v)})^{\top} \tilde{\mathbf{X}}^{(v)}$. In addition, $\mathbf{I}_d\in \mathbb{R}^{d \times d}$ is the identity matrix, where $d$ is the dimension of node representations.

\eat{
\begin{equation}
\label{eq:woodZ}
\begin{aligned}
    \tilde{\mathbf{Z}}^{(v)} = & \mathbf{X}(\tilde{\mathbf{X}}^{(v)})^{\top} \left[ \frac{1}{\alpha} \mathbf{I}_N - \right. \\
    & \left. \frac{1}{\alpha^2} \tilde{\mathbf{X}}^{(v)} \left( \mathbf{I}_d + \frac{1}{\alpha}(\tilde{\mathbf{X}}^{(v)})^{\top} \tilde{\mathbf{X}}^{(v)} \right)^{-1} (\tilde{\mathbf{X}}^{(v)})^{\top} \right] \tilde{\mathbf{X}}^{(v)}.
\end{aligned}
\end{equation}
Let $\mathbf{Q} = (\tilde{\mathbf{X}}^{(v)})^{\top} \tilde{\mathbf{X}}^{(v)}$. The matrix $\mathbf{B}$ can be simplified as:
\begin{equation}
    \mathbf{B} = \frac{1}{\alpha} \tilde{\mathbf{X}}^{(v)} \left[ \mathbf{I}_d - \frac{1}{\alpha} \left( \mathbf{I}_d + \frac{1}{\alpha}\mathbf{Q} \right)^{-1} \mathbf{Q} \right].
\end{equation}
Then, we obtain the transformed representation:
\begin{equation}
    \tilde{\mathbf{Z}}^{(v)} = \mathbf{X} \left[(\tilde{\mathbf{X}}^{(v)})^{\top} \mathbf{B}\right],
\end{equation}
}

From Eq. \eqref{eq:cloA} to Eq. \eqref{eq:woodZ}, the time complexity is transferred from the cubic complexity (\ie $\mathcal{O}(N^3)$) to the linear complexity, \ie $ \mathcal{O}(Nd^2 + d^3) $, where $ d $ is typically much smaller than the number of nodes $ N $, \ie $ d \ll N $.

To build upon the MGSL formulated in Eq. \eqref{eq:minJ}, we learn multiple graph structures from complementary masked feature views rather than a single graph structure. Specifically, we apply non-overlapping masks to the original feature matrix, making different masked matrices preserve distinct and complementary feature subsets. In this way, each graph learner observes a distinct feature subset and is encouraged to capture complementary structural relationships, thereby reducing reliance on any single masked observation and yielding more comprehensive node representations, \ie $\tilde{\mathbf{Z}}^{(v)} = \tilde{\mathbf{A}}^{(v)}\tilde{\mathbf{X}}^{(v)}$.

To theoretically justify the propagation generalization module, we analyze the generalization behavior of a learned graph structure under the feature recovery condition, as stated in the following theorem (The proof is provided in Appendix):

\begin{theorem}
    \label{thm:2.1}
    Consider the graph feature space $\mathbf{X}$ partitioned into two disjoint components: the observed subset $\tilde{\mathbf{X}}$ and the missing complement, such that their union constitutes the complete information. If there exists a graph structure matrix $\tilde{\mathbf{A}}$ that enables the exact recovery of the complete feature space solely from the observed subset (\textit{i.e.}, $\mathbf{X} = \tilde{\mathbf{A}}^{(v)} \tilde{\mathbf{X}}^{(v)}$), then the generalization bound of a GNN operating on the learned structure can be further tightened.
\end{theorem}

Theorem \ref{thm:2.1} shows that a learned graph structure satisfying the feature recovery condition can lead to a tighter generalization bound, thereby providing theoretical support for feature recovery as a generalization-enhancing objective. In our propagation generalization module, each graph structure $\tilde{\mathbf{A}}^{(v)}$ is optimized to reconstruct the original feature matrix from a complementary masked feature matrix $\tilde{\mathbf{X}}^{(v)}$. Therefore, the resulting representation $\tilde{\mathbf{Z}}^{(v)}=\tilde{\mathbf{A}}^{(v)}\tilde{\mathbf{X}}^{(v)}$ is encouraged to inherit the generalization property characterized by Theorem \ref{thm:2.1}. By applying this process to multiple complementary masked views, DGSF reduces the reliance on any single masked observation and provides a theoretically supported basis for multi-representation generation.

\subsection{Fusion Generalization}  \label{sec:fuseGeneral}
After obtaining $V$ representation matrices for $V$ masked representation matrices, the fusion generalization is proposed to fuse  $V$ representation matrices to output a final representation matrix. 
Traditional graph fusion strategies typically rely on the feature concatenation or the global attention mechanisms \cite{xiao2024graph}. However, these methods often ignore node diversity by treating all nodes uniformly. These conventional methods fail to adaptively account for varying structural qualities and reliabilities across nodes within different graphs, particularly under the random perturbations of feature masking. To address the above issue, we take into account the node distinctions and the generalization ability for fusion representation, consisting of a confidence prediction network (ConfidNet), adaptive Relative Calibration (ARC), and dynamic fusion.

To accurately evaluate the potential quality of each graph structure in a self-supervised setting, we design a lightweight confidence prediction network (\ie ConfidNet). This module maps the high-dimensional node representations $  \tilde{\mathbf{Z}}^{(v)}(u)  $ from each view to a scalar score via a multi-layer perceptron $  c_\phi(\cdot)  $, followed by sigmoid normalization to yield the confidence score:
\begin{equation}
s_v(u) = \sigma(c_\phi(\tilde{\mathbf{Z}}^{(v)}(u))) ,
\end{equation}
where $ s_v(u) \in (0,1) $ serves as the confidence score for the $ v $-th graph structure on node $ u $. This score measures the quality of the learned graph structure on the current node. 
Notably, without explicit labels, ConfidNet is implicitly optimized through the gradient backpropagation. That is,  graph structures that reduce the overall loss are assigned higher scores.

Relying solely on the absolute score $s_v(u)$ makes it difficult to differentiate dominant structures from suboptimal ones in competitive scenarios. To enhance distinguishability and highlight high-quality graph structure in a competitive environment, we introduce the Adaptive Relative Calibration (ARC) coefficient $ k_v(u) $. This strategy shifts the evaluation from an absolute scale to a relative one, utilizing the ``optimal graph structure'' as a dynamic anchor point:
\begin{equation}
k_v(u) = \frac{s_v(u)}{\max_{j \in \{1,\dots,V\}} s_j(u) + \epsilon} ,
\end{equation}
where the $ \max(\cdot) $ operation dynamically captures the confidence upper bound of the current node across all graph structures, and $  \epsilon  $ is a small constant for numerical stability. The working principle of ARC is similar to a soft ``non-maximum suppression''. Specifically, it forces each graph structure to compare with the current strongest graph structure. For suboptimal graph structures (\ie $ s_v(u) \ll \max s_j(u) $), the calibration coefficient $ k_v(u) $ is significantly compressed to near zero, effectively suppressing them during the process of representation fusion. For the optimal graph structure, its coefficient approaches 1, ensuring that its high-quality features dominate the final representation.

Although $ k_v(u) $ establishes the relative advantage of the graph structures, directly employing it as a fusion weight may induce scale drift in the aggregated results. To convert these discrete relative coefficients into a strictly normalized probability distribution, we obtain the final node-level dynamic weight $ \bm{\omega}^{(v)}(u) $:
\begin{equation}
\bm{\omega}^{(v)}(u) = \frac{\exp(s_v(u) \cdot k_v(u))}{\sum_{j=1}^{V} \exp(s_j(u) \cdot k_j(u))} .
\end{equation}

This ensures dynamic adjustment of each structure's contribution, assigning higher weights to reliable graph structures while diminishing unreliable ones. Subsequently, the learned representations of all graph structures are weighted and aggregated to form the final fused representations:
\begin{equation}
\mathbf{Z}_{\text{fuse}}(u) = \sum_{v=1}^{V} \bm{\omega}^{(v)}(u) \tilde{\mathbf{Z}}^{(v)}(u) .
\end{equation}

Equivalently, its matrix form is listed as follows,
\begin{equation} 
\label{eq:fuse}
\mathbf{Z}_{\text{fuse}} = \sum_{v=1}^{V} \bm{\omega}^{(v)} \odot \tilde{\mathbf{Z}}^{(v)},
\end{equation}
where $\odot$ denotes the element-wise multiplication with broadcasting over the feature dimension.

Overall, the proposed fusion generalization module adaptively integrates multiple graph representations by jointly considering their confidence and relative quality at each node. Through confidence estimation, relative calibration, and dynamic weighting, it emphasizes reliable structural information while suppressing less informative views, enabling the fused representation to exploit complementary graph structures more effectively.

\subsection{Graph Contrastive Learning}\label{sec:GCL}

Although the processes of both the multi-representation generation and the representation fusion provide theoretical guarantees for the generalization ability, $\mathbf{Z}_{\text{fuse}}$ is still primarily driven by the ``feature recovery'' signal and may lack prior topological constraints inherent in the original graph structure(\eg sparsity and low-rank properties). To address this, we align the raw representation $\mathbf{Z}$ with the fused representation $\mathbf{Z}_{\text{fuse}}$ using a contrastive objective. This alignment strengthens the consistency between the two views and provides and further enhances the generalizability of the learned representations.

Specifically, we map both representations to the latent subspace through a shared nonlinear projection head $ g(\cdot) $, obtaining the projected representations $ \mathbf{P} \in \mathbb{R}^{N \times d'} $ and $ \tilde{\mathbf{P}} \in \mathbb{R}^{N \times d'}  $:
\begin{equation}
\mathbf{P} = g(\mathbf{Z}), \quad \tilde{\mathbf{P}} = g(\mathbf{Z}_{\text{fuse}}).
\end{equation}

To measure the consistency between these two representations, we design an objective function $ \mathcal{L} $ that includes the alignment loss and uniformity constraints  as follows:
\begin{equation} 
\begin{aligned}
\label{eq:loss}
    \mathcal{L} &= \underbrace{\sum_{n=1}^N |\mathbf{p}_n - \tilde{\mathbf{p}}_n|_2^2}_{\mathcal{L}_{align}}  \\
     &\quad + \gamma \underbrace{\log \left( \sum_{i,j=1}^{d'} e^{\sum_{n=1}^N (p_{ni} p_{nj} + \tilde{p}_{ni} \tilde{p}_{nj})} \right)}_{\mathcal{L}_{uniform}} ,
\end{aligned}
\end{equation}
where the indices $ i $ and $ j $ denote the $ i $-th and $ j $-th feature dimensions in the mapped vector space, respectively, while $ \gamma $ is a non-negative balancing coefficient. The alignment loss $ \mathcal{L}_{\text{align}} $ forces two representations to align in the latent space by minimizing the Euclidean distance between $ \mathbf{P} $ and $ \tilde{\mathbf{P}} $, thereby maintaining the consistency of the representations. The uniformity constraint $ \mathcal{L}_{\text{uniform}} $ uses the Log-Sum-Exp regularization term to ensure that the projected representations are uniformly distributed across the dimensions, preventing the model from outputting degenerate constant solutions. 

The proposed objective in Eq.~\ref{eq:loss} follows the alignment-uniformity formulation of Wang and Isola~\cite{wang2020understanding}, which is asymptotically equivalent to an InfoNCE-style contrastive loss. Existing analyses~\cite{saunshi2019theoretical, haochen2021provable} further establish that minimizing such contrastive objectives directly upper-bounds the downstream generalization error, so by aligning $\mathbf{Z}_{\text{fuse}}$ with the topology-aware view $\mathbf{Z}$
 our framework inherits these provable generalization benefits.


\section{Experiments} \label{sec:EXP}
In this section, we conduct experiments on both heterogeneous and homogeneous graph datasets to evaluate the proposed DGSF according to different downstream tasks, and compare it with methods designed for heterogeneous and homogeneous graphs.


\begin{table*}[!ht]

\centering
\resizebox{\textwidth}{!}{
\begin{tabular}{lcccccccc}
\toprule
\multirow{2}{*}{\textbf{Method}} & \multicolumn{2}{c}{\textbf{ACM}} & \multicolumn{2}{c}{\textbf{Yelp}} & \multicolumn{2}{c}{\textbf{DBLP}} & \multicolumn{2}{c}{\textbf{Aminer}} \\
\cmidrule(lr){2-3} \cmidrule(lr){4-5} \cmidrule(lr){6-7} \cmidrule(lr){8-9}
 & Macro-F1 & Micro-F1 & Macro-F1 & Micro-F1 & Macro-F1 & Micro-F1 & Macro-F1 & Micro-F1 \\
\midrule
GCN       & $86.9\pm0.2$ & $87.0\pm0.3$ & $85.0\pm0.6$ & $87.4\pm0.8$ & $90.2\pm0.2$ & $90.9\pm0.5$ & $64.5\pm0.7$ & $71.5\pm0.9$ \\
GAT       & $85.0\pm0.4$ & $84.9\pm0.3$ & $86.4\pm0.5$ & $88.2\pm0.7$ & $91.0\pm0.4$ & $92.1\pm0.2$ & $63.8\pm0.4$ & $70.6\pm0.7$ \\
\midrule
HAN       & $89.4\pm0.2$ & $89.2\pm0.2$ & $90.5\pm1.2$ & $90.7\pm1.4$ & $91.2\pm0.4$ & $92.0\pm0.5$ & $65.3\pm0.7$ & $72.8\pm0.4$ \\
HGT       & $91.5\pm0.7$ & $91.6\pm0.6$ & $89.9\pm0.5$ & $90.2\pm0.6$ & $90.9\pm0.6$ & $91.7\pm0.8$ & $64.5\pm0.5$ & $71.0\pm0.7$ \\
DMGI      & $89.8\pm0.1$ & $89.8\pm0.1$ & $82.9\pm0.8$ & $85.8\pm0.9$ & $92.1\pm0.2$ & $92.9\pm0.3$ & $63.8\pm0.4$ & $67.6\pm0.5$ \\
HeCo      & $88.3\pm0.3$ & $88.2\pm0.2$ & $85.3\pm0.7$ & $87.9\pm0.6$ & $91.0\pm0.3$ & $91.6\pm0.2$ & $71.8\pm0.9$ & $78.6\pm0.7$ \\
HGMAE     & $90.5\pm0.5$ & $90.6\pm0.7$ & $90.5\pm0.7$ & $90.7\pm0.5$ & $92.9\pm0.5$ & $93.4\pm0.6$ & $72.3\pm0.9$ & $80.3\pm1.2$ \\
DMG       & $91.0\pm0.3$ & $90.9\pm0.4$ & $90.8\pm0.5$ & $91.2\pm0.6$ & $93.3\pm0.2$ & $94.0\pm0.3$ & $72.0\pm0.7$ & $79.5\pm0.9$ \\
InfoMGF       & $92.0\pm0.2$ & $91.8\pm0.3$ & $92.6\pm0.4$ & $91.9\pm0.2$ & $93.2\pm0.3$ & $93.8\pm0.3$ & $74.5\pm0.5$ & $83.3\pm0.5$ \\
LatGRL       & $92.2\pm0.4$ & $92.2\pm0.4$ & $93.0\pm0.3$ & $92.4\pm0.2$ & $93.7\pm0.3$ & $94.2\pm0.4$ & $71.7\pm0.7$ & $78.6\pm0.5$ \\
RASH       & $92.5\pm0.3$ & $92.7\pm0.2$ & $93.3\pm0.4$ & $92.8\pm0.3$ & $91.4\pm0.5$ & $92.6\pm0.8$ & $73.4\pm0.6$ & $82.2\pm0.5$ \\
\textbf{DGSF} & $\mathbf{93.0\pm0.4}$ & $\mathbf{92.9\pm0.4}$ & $\mathbf{93.8\pm0.3}$ & $\mathbf{93.3\pm0.4}$ & $\mathbf{94.1\pm0.3}$ & $\mathbf{94.6\pm0.4}$ & $\mathbf{80.7\pm0.4}$ & $\mathbf{88.3\pm0.7}$ \\
\bottomrule
\end{tabular}
}
\caption{Classification performance on heterogeneous graph datasets. The highest results are highlighted in bold.}
\label{tab:mainHete}
\end{table*}

\begin{table*}[!ht]

\centering
\resizebox{\textwidth}{!}{
\begin{tabular}{lcccccccc}
\toprule
\multirow{2}{*}{\textbf{Method}} & \multicolumn{2}{c}{\textbf{Amazon-Photo}} & \multicolumn{2}{c}{\textbf{Amazon-Computers}} & \multicolumn{2}{c}{\textbf{Coauther-CS}} & \multicolumn{2}{c}{\textbf{Coauther-Physics}} \\
\cmidrule(lr){2-3} \cmidrule(lr){4-5} \cmidrule(lr){6-7} \cmidrule(lr){8-9}
 & Macro-F1 & Micro-F1 & Macro-F1 & Micro-F1 & Macro-F1 & Micro-F1 & Macro-F1 & Micro-F1 \\
\midrule
GCN       & $90.5\pm0.3$ & $92.5\pm0.2$ & $84.0\pm0.4$ & $86.4\pm0.3$ & $90.1\pm0.8$ & $93.0\pm0.5$ & $93.8\pm0.6$ & $95.6\pm0.6$ \\
GAT       & $90.2\pm0.5$ & $91.8\pm0.4$ & $83.2\pm0.2$ & $85.7\pm0.4$ & $89.7\pm0.3$ & $92.3\pm0.5$ & $93.6\pm0.7$ & $95.5\pm0.5$ \\
\midrule
DGI       & $89.3\pm0.2$ & $91.6\pm0.3$ & $79.3\pm0.3$ & $83.9\pm0.5$ & $89.4\pm0.6$ & $92.2\pm0.8$ & $93.2\pm0.7$ & $94.5\pm0.5$ \\
MVGRL     & $90.1\pm0.3$ & $91.7\pm0.4$ & $84.6\pm0.6$ & $86.9\pm0.5$ & $89.3\pm0.4$ & $92.1\pm0.7$ & $93.6\pm0.6$ & $95.3\pm0.7$ \\
GRACE     & $90.3\pm0.5$ & $91.9\pm0.3$ & $84.2\pm0.3$ & $86.8\pm0.5$ & $90.2\pm0.8$ & $93.0\pm0.6$ & $94.2\pm0.5$ & $95.7\pm0.4$ \\
GCA       & $91.1\pm0.4$ & $92.4\pm0.4$ & $85.9\pm0.5$ & $87.7\pm0.3$ & $90.1\pm0.3$ & $92.9\pm0.5$ & $94.1\pm0.6$ & $95.7\pm0.3$ \\
G-BT      & $91.5\pm0.4$ & $92.6\pm0.6$ & $86.2\pm0.3$ & $88.1\pm0.5$ & $90.0\pm0.7$ & $93.0\pm0.5$ & $93.0\pm0.6$ & $95.1\pm0.4$ \\
COSTA     & $91.3\pm0.4$ & $92.5\pm0.3$ & $86.4\pm0.3$ & $88.3\pm0.4$ & $90.1\pm0.6$ & $93.0\pm0.7$ & $94.0\pm0.4$ & $95.7\pm0.6$ \\
MGDGCN      & $89.7\pm0.6$ & $91.2\pm0.5$ & $83.6\pm0.7$ & $84.8\pm0.4$ & $90.3\pm0.6$ & $92.7\pm0.4$ & $93.1\pm0.5$ & $94.3\pm0.3$ \\
IsoC-VGAE      & $91.5\pm0.3$ & $92.7\pm0.5$ & $86.3\pm0.4$ & $87.7\pm0.6$ & $90.5\pm0.4$ & $93.1\pm0.7$ & $93.7\pm0.3$ & $94.8\pm0.5$ \\
FPGC      & $92.1\pm0.4$ & $\mathbf{93.9\pm0.5}$ & $86.8\pm0.3$ & $88.2\pm0.4$ & $90.9\pm0.3$ & $93.5\pm0.6$ & $93.9\pm0.4$ & $95.0\pm0.6$ \\
\textbf{DGSF} & $\mathbf{92.5\pm0.4}$ & $93.7\pm0.3$ & $\mathbf{87.5\pm0.4}$ & $\mathbf{88.8\pm0.3}$ & $\mathbf{91.8\pm0.3}$ & $\mathbf{94.0\pm0.5}$ & $\mathbf{94.7\pm0.6}$ & $\mathbf{96.0\pm0.4}$ \\
\bottomrule
\end{tabular}
}
\caption{Classification performance on homogeneous graph datasets. The highest results are highlighted in bold.}
\label{tab:mainHomo}
\end{table*}

\subsection{Experimental Setup}

\subsubsection{Datasets}
We evaluate DGSF on eight heterogeneous and homogeneous graph datasets, including ACM, DBLP, Aminer, and Yelp \cite{wang2019heterogeneous,hu2019adversarial,lu2019relation}, co-purchase networks Photo and Computers \cite{shchur2018pitfalls}, co-authorship networks CS and Physics \cite{sinha2015overview}.

\subsubsection{Comparison Methods}

We compare DGSF with representative baselines for heterogeneous and homogeneous graphs. For heterogeneous graphs, we consider GCN \cite{kipf2017semisupervised}, GAT \cite{velivckovic2017graph}, HAN \cite{wang2019heterogeneous}, HGT \cite{hu2020heterogeneous}, DMGI \cite{park2020unsupervised}, HeCo \cite{wang2021self}, HGMAE \cite{tian2023heterogeneous}, DMG \cite{mo2023disentangled}, InfoMGF \cite{shen2024beyond}, LatGRL \cite{shen2025heterophily}, and RASH \cite{10.1145/3711896.3736936}. For homogeneous graphs, besides GCN and GAT, we consider DGI \cite{velivckovicdeep}, MVGRL \cite{hassani2020contrastive}, GRACE \cite{zhu2020deep}, GCA \cite{zhu2021graph}, G-BT \cite{bielak2022graph}, COSTA \cite{zhang2022costa}, MGDGCN \cite{gan2022multigraph}, IsoC-VGAE \cite{11088232}, and FPGC \cite{xie2025one}. Among them, MGDGCN, InfoMGF, and LatGRL are representative MGSL baselines.

\subsubsection{‌Evaluation Protocol‌}
Following the self-supervised graph representation learning protocol \cite{jing2021hdmi,mo2024self}, we evaluate the learned label-free embeddings on node classification using a linear classifier. We report Macro-F1 and Micro-F1 as evaluation metrics.

\begin{table*}[!ht]
\centering
\footnotesize
\renewcommand{\arraystretch}{0.9}
\begin{tabular*}{\textwidth}{@{\extracolsep{\fill}} l@{\hspace{0.5em}}|@{\hspace{0.5em}}ccccccccc @{}}
\toprule
\multicolumn{1}{c}{\multirow{2}{*}{Method}} & \multicolumn{1}{c}{\multirow{2}{*}{Set.}} & \multicolumn{2}{c}{Photo} & \multicolumn{2}{c}{Computers} & \multicolumn{2}{c}{CS} & \multicolumn{2}{c}{Physics} \\
 \cmidrule(lr){3-4} \cmidrule(lr){5-6} \cmidrule(lr){7-8} \cmidrule(lr){9-10}
\multicolumn{1}{c}{} & \multicolumn{1}{c}{} & Macro & Micro & Macro & Micro & Macro & Micro & Macro & Micro \\
\midrule
\multirow{3}{*}{GCN} & C & $52.2\pm0.9$ & $63.1\pm0.8$ & $42.5\pm1.1$ & $67.7\pm0.6$ & $59.5\pm0.7$ & $87.8\pm0.4$ & $74.4\pm0.7$ & $92.0\pm0.5$ \\
 & F & $85.8\pm0.3$ & $87.4\pm0.5$ & $61.2\pm0.6$ & $78.3\pm0.5$ & $\mathbf{78.1\pm0.6}$ & $\mathbf{83.1\pm0.4}$ & $86.7\pm0.5$ & $89.6\pm0.3$ \\
 & S & $15.2\pm1.3$ & $31.8\pm1.2$ & $12.4\pm1.4$ & $42.3\pm1.1$ & $32.3\pm1.1$ & $44.8\pm0.9$ & $36.6\pm1.2$ & $59.3\pm0.8$ \\
\addlinespace
\multirow{3}{*}{IsoC-VGAE} & C & $49.0\pm0.9$ & $60.6\pm0.9$ & $39.8\pm1.1$ & $64.9\pm0.8$ & $52.7\pm0.7$ & $84.8\pm0.3$ & $73.3\pm0.6$ & $89.9\pm0.4$ \\
 & F & $86.8\pm0.3$ & $88.7\pm0.3$ & $60.2\pm0.9$ & $77.8\pm0.6$ & $75.0\pm0.7$ & $82.0\pm0.5$ & $86.7\pm0.3$ & $88.9\pm0.4$ \\
 & S & $12.5\pm1.9$ & $31.1\pm1.7$ & $9.3\pm1.5$ & $39.3\pm1.0$ & $37.5\pm1.2$ & $45.5\pm1.1$ & $44.8\pm0.9$ & $60.0\pm0.8$ \\
\addlinespace
\multirow{3}{*}{MGDGCN} & C & $29.1\pm1.0$ & $51.0\pm0.8$ & $2.4\pm3.2$ & $13.4\pm1.4$ & $1.6\pm3.5$ & $5.5\pm2.5$ & $81.8\pm0.4$ & $92.8\pm0.4$ \\
 & F & $6.1\pm1.3$ & $25.4\pm1.1$ & $5.5\pm1.8$ & $37.7\pm1.1$ & $62.6\pm0.6$ & $80.5\pm0.5$ & $83.0\pm0.6$ & $86.9\pm0.3$ \\
 & S & $5.0\pm1.4$ & $25.1\pm1.3$ & $5.5\pm1.5$ & $37.7\pm1.2$ & $19.8\pm1.3$ & $35.3\pm1.1$ & $23.2\pm1.2$ & $52.0\pm0.7$ \\
\addlinespace
\multirow{3}{*}{FPGC} & C & $62.1\pm0.7$ & $75.6\pm0.5$ & $47.1\pm0.8$ & $72.9\pm0.5$ & $88.5\pm0.4$ & $90.5\pm0.3$ & $90.3\pm0.5$ & $94.1\pm0.4$ \\
 & F & $76.3\pm0.5$ & $83.7\pm0.5$ & $60.0\pm0.7$ & $73.7\pm0.7$ & $74.9\pm0.6$ & $79.2\pm0.6$ & OOM & OOM \\
 & S & $11.5\pm1.5$ & $21.1\pm1.4$ & $13.7\pm1.4$ & $34.1\pm1.7$ & $62.9\pm0.6$ & $68.6\pm0.7$ & OOM & OOM \\
\addlinespace
\multirow{3}{*}{\textbf{DGSF}} & C & $\mathbf{75.3\pm0.6}$ & $\mathbf{88.2\pm0.2}$ & $\mathbf{66.9\pm0.5}$ & $\mathbf{74.5\pm0.3}$ & $\mathbf{88.6\pm0.2}$ & $\mathbf{93.7\pm0.4}$ & $\mathbf{91.1\pm0.2}$ & $\mathbf{95.5\pm0.6}$ \\
 & F & $\mathbf{87.3\pm0.2}$ & $\mathbf{88.8\pm0.2}$ & $\mathbf{61.7\pm0.4}$ & $\mathbf{78.5\pm0.2}$ & $76.1\pm0.3$ & $82.6\pm0.3$ & $\mathbf{88.2\pm0.2}$ & $\mathbf{91.0\pm0.2}$ \\
 & S & $\mathbf{70.3\pm0.4}$ & $\mathbf{78.3\pm0.5}$ & $\mathbf{24.7\pm0.9}$ & $\mathbf{55.7\pm0.6}$ & $\mathbf{80.0\pm0.5}$ & $\mathbf{84.9\pm0.2}$ & $\mathbf{78.4\pm0.3}$ & $83.2\pm0.2$ \\
\bottomrule
\end{tabular*}
\caption{Generalization performance under Cluster Split (C), Feature Shift (F), and Structure Shift (S) on Amazon and Coauthor datasets. The highest results are highlighted in bold. ``OOM'' denotes out of memory.}
\label{tab:generalization_Homo_main}
\end{table*}

\subsection{Effectiveness Analysis}

\subsubsection{Effectiveness on the Heterogeneous Graph}

We first evaluate the effectiveness of DGSF on heterogeneous graph datasets by reporting the node classification results (i.e., Macro-F1 and Micro-F1) in Table~\ref{tab:mainHete}. The results show that DGSF consistently achieves the best performance across all four benchmark datasets, namely ACM, Yelp, DBLP, and Aminer, demonstrating its effectiveness in learning discriminative representations from heterogeneous graph structures.

Specifically, compared with the strongest baseline for each evaluation metric, DGSF achieves an average improvement of approximately $1.7$ percentage points across the four datasets. Notably, on the Aminer dataset, DGSF outperforms InfoMGF by $6.2$ and $5.0$ percentage points in Macro-F1 and Micro-F1, respectively. These results demonstrate that DGSF can effectively capture latent structural information and complementary semantic relationships in heterogeneous graphs, thereby learning more discriminative node representations.

\subsubsection{Effectiveness on the Homogeneous Graph}

We further evaluate DGSF on homogeneous graph datasets by reporting the node classification results (i.e., Macro-F1 and Micro-F1) in Table~\ref{tab:mainHomo}. DGSF achieves the best performance on seven out of eight evaluation metrics across the four datasets, including two co-purchase networks and two co-authorship networks. Specifically, it consistently outperforms GCN and GAT, while surpassing IsoC-VGAE and FPGC on most metrics. Notably, on Coauthor-Physics, DGSF achieves a Micro-F1 of $96.0\%$, outperforming the strongest baseline ($95.7\%$) by $0.3$ percentage points.

This advantage may be attributed to DGSF's ability to capture complementary structural information. Unlike GCN, which relies heavily on the original topology, DGSF learns multiple latent graph structures and adaptively fuses their representations. By emphasizing reliable views and suppressing less informative ones, DGSF produces more robust node representations.

\subsection{Generalization Analysis}\label{sec:ood-generalization}

To evaluate the generalization ability of DGSF, we conduct node classification under three settings: Cluster Split (C), Feature Shift (F), and Structure Shift (S). Cluster Split evaluates generalization to unseen graph regions by partitioning graphs into disjoint subgraphs. Feature Shift perturbs node attributes while preserving topology and labels, whereas Structure Shift resamples graph edges while preserving node features and labels. For the latter two settings, we follow the out-of-distribution protocols in~\cite{wu2023energy}.

Table~\ref{tab:generalization_Homo_main} reports the results under these settings. Overall, DGSF achieves the best or tied-best performance on 22 out of 24 evaluation metrics. It performs best across all metrics under Cluster Split and Structure Shift, and on six out of eight metrics under Feature Shift. Notably, DGSF consistently outperforms all baselines under Structure Shift, demonstrating its robustness to topological perturbations and diverse graph distribution shifts.

\section{Conclusion}

In this paper, we proposed the Dynamic Graph Structural Fusion (DGSF) framework, a novel self-supervised method for MGSL that addresses the generalization limitations in existing GSL approaches. DGSF achieves sequential generalization guarantees through two core innovations: a multi-mask augmentation strategy that captures complementary information among multiple structures with linear computational complexity, and a fusion generalization module for node-adaptive weighting, further tightening generalization bounds. Additionally, we introduce graph contrastive learning to align the fused representations with the original topological priors, ensuring the effectiveness of the aforementioned modules. Extensive experiments on eight benchmark datasets demonstrate the effectiveness and generalization ability of DGSF over representative baselines.



\bibliography{aaai2027}


\appendix

\section{Derivation Process and Proofs of Theorems} \label{sec:Proof}
\subsection{Proof of Theorem~1} \label{sec:Proofthm2.1}

\noindent\textbf{Theorem~1.}
\textit{
Consider the graph feature space $\mathbf{X}$ partitioned into two disjoint components: the observed subset $\tilde{\mathbf{X}}$ and the missing complement, such that their union constitutes the complete information. If there exists a graph structure matrix $\tilde{\mathbf{A}}$ that enables the exact recovery of the complete feature space solely from the observed subset (\textit{i.e.}, $\mathbf{X} = \tilde{\mathbf{A}}^{(v)} \tilde{\mathbf{X}}^{(v)}$), then the generalization bound of a GNN operating on the learned structure can be further tightened.
}

\begin{proof}

We introduce the Complexity Measure to help us understand the generalization ability of model. It is the current mainstream method to measure the generalization ability of the model \cite{neyshabur2017exploring}, which describes the \textbf{a lower complexity measure
means a better generalization ability}. We follow \cite{natekar2020representation} to adopt  Consistency of Representations as our Complexity Measure, which is designed based on the Davies-Bouldin Index \cite{davies1979cluster}. Formally,  for a given dataset and a given layer of a model, the Davies-Bouldin Index can be written as follows:

    \begin{equation}
        S_{a}=\left(\frac{1}{n_{a}} \sum_{\tau}^{n_{a}}\left|O_{a}^{(i)}-\mu_{O_{a}}\right|^{p}\right)^{1 / p} \text { for } a=1 \cdots k
    \end{equation}
    \begin{equation}
        M_{a, b}=\left\|\mu_{O_{a}}-\mu_{O_{b}}\right\|_{p} \quad \text { for } a, b=1 \cdots k,
    \end{equation}
where $a$, $b$ are two different classes, $O_{a}^{(i)}$ is the model smoothed feature of node $i$ belonging to class $a$, $\mu_{O_{a}}$ is the cluster centroid of the representations of class $a$, here we set $p=2$, thus $S_{a}$ measures the intra-class distance of class $a$ and $M_{a, b}$ is a measure of inter-class distance between class $a$ and $b$. Then, we can define complexity measure based on the Davies-Bouldin Index as follows:
    \begin{equation}
        C=\frac{1}{k} \sum_{i=0}^{k-1} \max _{a \neq b} \frac{S_{a}+S_{b}}{M_{a, b}}.
    \end{equation}

We define $P_{0}$ as the probability that a node's neighbor belongs to the '0-th' class, and $I_{0}$ as the probability that the node itself belongs to the '0-th' class. Thus, we can calculate the cluster centroid after model smoothed features:

\begin{equation}
\begin{aligned}
    \mu_{O_{0}} &= \mathbb{E}[O_{0}^{i}] = \mathbb{E}[\mathbf{W}\sum_{j\in\mathcal{N}_{i}}\frac{1}{d_{i}}\mathbf{X}^{j}]\\
    &=\mathbf{W}(I_{0}P_{0}\mu_{X_{0}} + I_{0}(1-P_{0})\mu_{X_{1}}),
\end{aligned}
\end{equation}
where $\mathbf{X}^{j}$ is the 'j-th' node feature and $\mu_{X_{i}}$ is the cluster centroid of the node features of class $i$. Likewise, we have:

\begin{equation}
    \mu_{O_{1}} =\mathbf{W}(I_{1}P_{1}\mu_{X_{1}} + I_{1}(1-P_{1})\mu_{X_{0}}).
\end{equation}

Then, the $M_{0,1}$ can be computed by:

\begin{equation}
\begin{aligned}
    M_{0,1} &= \left\|\mu_{O_{a}} - \mu_{O_{b}}\right\| \\
    &= \left\| \mathbf{W} \left( I_{0}P_{0}\mu_{X_{0}} + I_{0}(1-P_{0})\mu_{X_{1}} - \right. \right.  \\
    & \quad \left. \left. (I_{1}P_{1}\mu_{X_{1}} + I_{1}(1-P_{1})\mu_{X_{0}}) \right) \right\| \\
    &= \left\| \mathbf{W} \left( I_{0}P_{0}\mu_{X_{0}} + I_{0}\mu_{X_{1}} - I_{0}P_{0}\mu_{X_{1}} - I_{1}P_{1}\mu_{X_{1}} \right. \right.  \\
    & \quad \left. \left. - I_{1}\mu_{X_{0}} + I_{1}P_{1}\mu_{X_{0}} \right) \right\| \\
    &= (I_{0}P_{0} + I_{1}P_{1}) \left\| \mathbf{W}(\mu_{X_{0}} - \mu_{X_{1}}) \right\| + \left\| I_{0}\mu_{X_{1}} - I_{1}\mu_{X_{0}} \right\| \\
    &\le (I_{0}P_{0} + I_{1}P_{1}) \left\| \mathbf{W}(\mu_{X_{0}} - \mu_{X_{1}}) \right\| + \left\| \mu_{X_{1}} \right\| + \left\| \mu_{X_{0}} \right\|.
\end{aligned}
\end{equation}

Then $S_{0}^{2}$ is calculated by:

\begin{equation}
\begin{aligned}
S_{0}^{2} &= \mathbb{E}\left[\left\| O_{0}^{(i)} - \mu_{O_{0}} \right\|^{2}\right] = \mathbb{E}\left[ \langle O_{0}^{(i)} - \mu_{O_{0}}, O_{0}^{(i)} - \mu_{O_{0}} \rangle \right] \\
&= \mathbb{E}\left[(I_{0}P_{0})(I_{0}P_{0}(X_{0} - \mu_{X_{0}})^{T} \mathbf{W}^{T} \mathbf{W} (X_{0} - \mu_{X_{0}})) \right] \\
& + \mathbb{E}\left[ I_{0}(1 - P_{0}) I_{0}(1 - P_{0}) (X_{1} - \mu_{X_{1}})^{T} \mathbf{W}^{T} \mathbf{W} (X_{1} - \mu_{X_{1}}) \right] \\
&= I_{0}^{2}P_{0}^{2} \mathbb{E}\left[\left\| \mathcal{W}(X_{0} - \mu_{X_{0}})\right\|\right] \\
& \quad + I_{0}^{2}(1 - P_{0})^{2} \mathbb{E}\left[\left\| \mathcal{W}(X_{1} - \mu_{X_{1}})\right\|\right].
\end{aligned}
\end{equation}

Similarly, we have:

\begin{equation}
\begin{aligned}
S_{1}^{2} &= \mathbb{E}\left[\left\| O_{1}^{(i)} - \mu_{O_{1}} \right\|^{2}\right] = \mathbb{E}\left[\langle O_{1}^{(i)} - \mu_{O_{1}}, O_{1}^{(i)} - \mu_{O_{1}} \rangle \right] \\
 &= \mathbb{E}\left[(I_{1}P_{1})(I_{1}P_{1}(X_{1} - \mu_{X_{1}})^{T} \mathbf{W}^{T} \mathbf{W} (X_{1} - \mu_{X_{1}})) \right] \\
 & + \mathbb{E}\left[ I_{1}(1 - P_{1})I_{1}(1 - P_{1})(X_{0} - \mu_{X_{0}})^{T} \mathbf{W}^{T} \mathbf{W} (X_{0} - \mu_{X_{0}}) \right] \\
 &= I_{1}^{2}P_{1}^{2} \mathbb{E}\left[\left\| \mathcal{W}(X_{1} - \mu_{X_{1}}) \right\|\right] \\
 & + I_{1}^{2}(1 - P_{1})^{2} \mathbb{E}\left[\left\| \mathcal{W}(X_{0} - \mu_{X_{0}}) \right\|\right].
 \label{eq:s12}
\end{aligned}
\end{equation}

where $<\cdot , \cdot >$ is inner production. To rewrite the above function,we first derive the following inequality,\ie
\begin{equation}
a^2 b + (1-a)^2 c \ge \frac{bc}{b+c}, \quad \text{for } 0 \le a \le 1, \; b,c > 0.
\label{eq:sajiao}
\end{equation}
To prove the inequaility in Eq.~\eqref{eq:sajiao}, We define the function:
\begin{equation}
f(a) = a^2 b + (1-a)^2 c - \frac{bc}{b+c}.
\end{equation}

Taking the derivative, we have:
\begin{equation}
f'(a) = 2ab - 2c + 2ac.
\end{equation}

Setting $f'(a)=0$, we obtain $a = \frac{c}{b+c}$. Substituting back, we have:
\begin{equation}
f\left(\frac{c}{b+c}\right) =\left(\frac{c}{b+c}\right)^2 b + \left(\frac{b}{b+c}\right)^2 c -\frac{bc}{b+c} = 0.
\end{equation}

Moreover, the second derivative is:
\begin{equation}
f''(a) = 2(b+c) \ge 0,
\end{equation}
which implies $f(a)$ is convex and achieves its minimum at $a = \frac{c}{b+c}$. Therefore, $f(a) \ge 0$ holds for all $0 \le a \le 1$. Thus, we prove the inequality in Eq.~\eqref{eq:sajiao}.

Given the above inequality in Eq.~\eqref{eq:sajiao}, for Eq.~\eqref{eq:s12}, let $\sigma_{0}^{2}=\mathbb{E}[\left\| \mathcal{W}(X_{0}-\mu_{X_{0}})\right\|]$ and $\sigma_{1}^{2}=\mathbb{E}[\left\| \mathcal{W}(X_{1}-\mu_{X_{1}})\right\|]$, then the above equation can then be simplified to:

\begin{equation}
S_{0}^{2} =(I_{0}P_{0})^{2}\sigma_{0}^{2} + (I_{0}(1-P_{0}))^{2}\sigma_{1}^{2} \ge I_{0}^{2}\frac{\sigma_{0}^{2}\sigma_{1}^{2}}{\sigma_{0}^{2} + \sigma_{1}^{2}}.
\end{equation}
Similarly, we have:
\begin{equation}
S_{1}^{2} =(I_{1}P_{1})^{2}\sigma_{1}^{2} + (I_{1}(1-P_{1}))^{2}\sigma_{1}^{2} \ge I_{1}^{2}\frac{\sigma_{0}^{2}\sigma_{1}^{2}}{\sigma_{0}^{2} + \sigma_{1}^{2}}.
\end{equation}

Then the complexity measure can be represented as:

\begin{equation}
\label{eq:c}
\begin{aligned}
C&=\frac{\sqrt{S_{0}^{2}+S_{1}^{2}+2 S_{0} \cdot S_{1}}}{M_{0,1}} \\
& \geq \frac{2 \sigma_{0} \sigma_{1}(I_{0}+I_{1})^{2}}{\sqrt{\sigma_{0}^{2}+\sigma_{1}^{2}} \cdot \mathbf{B}}.
\end{aligned}
\end{equation}
where $\mathbf{B} = ((I_{0}P_{0} +I_{1}P_{1}) \left\| \mathbf{W}(\mu_{X_{0}} - \mu_{X_{1}})\right\| + \left\| \mu_{X_{1}}\right\| + \left\|\mu_{X_{0}}\right\|)$.

Thus, we obtain a lower bound of complexity measure. Also this is the upper bound of the generalization ability. Notice that $\sigma_{0}$ and $\sigma_{1}$ could not be zero, otherwise, the classification problem is meaningless. We observe the above equation for nodes with unknown labels and analysis the relationship between the distribution of label $I_{0}, I_{1}$ and the lower bound of complexity measure, we find that the probability of their own label (\ie $I_{0}$ or $I_{1}$) and the probability of their neighbors' labels (\ie $P_{0}$ or $P_{1}$) affect the upper bound on their generalization ability. Since $I_{0}+I_{1} = 1$, we analyze term $(I_{0}P_{0} +I_{1}P_{1})$,

\begin{equation}
    (I_{0}P_{0} +I_{1}P_{1}) = \frac{1}{n}\sum_{i}^{n}I_{0,i}P_{0,i} + I_{1,i}P_{1,i}
\end{equation}
where $I_{0,i} \in \{0,1\}$ is the binary probability that the 'i-th' node label belongs to class $0$ where $I_{1,i} = 1- I_{0,i}$  and $P_{0,i}$ is the probability that the 'i-th' node whose neighbor belongs to class $0$. In order to minimize the lower bound of complexity measure, \ie to maximize the upper bound of generalization ability, it is necessary to maximize $(I_{0}P_{0} +I_{1}P_{1})$ here. Obviously, the maximum $(I_{0}P_{0} +I_{1}P_{1})$ is obtained at $I_{0, i} = argmax(P_{1, i}P_{0, i})$.

Let's look at the Label Propagation Algorithm(LPA). For nodes with unknown labels,
\begin{equation}
    \widehat{y}_{i} = \frac{1}{d_{i}}\sum_{j\in \mathcal{N}_{i}} y_{j}.
\end{equation}
Then the probability that the LPA predicts that the 'i-th' node belongs to class 0 can be obtained:
\begin{equation}
\begin{aligned}
    \widehat{I}_{0,i} &= argmax(\frac{1}{d_{i}}\sum_{j\in \mathcal{N}_{i}} y_{i}==1, \frac{1}{d_{i}}\sum_{j\in \mathcal{N}_{i}} y_{i}==0) \\
    &= argmax(P_{1, i}P_{0, i}).
\end{aligned}
\end{equation}

Similarly, the probability of predicting the 'i-th' node to belong to class 1 is:
\begin{equation}
\begin{aligned}
    \widehat{I}_{1,i} &= argmax(\frac{1}{d_{i}}\sum_{j\in \mathcal{N}_{i}} y_{i}==0, \frac{1}{d_{i}}\sum_{j\in \mathcal{N}_{i}} y_{i}==1) \\
    &= argmax(P_{0, i}P_{1, i}).
\end{aligned}
\end{equation}

Thus, the upper bound on the generalization ability is maximized when the labels of the unknown label set are distributed as LPA-generated labels.

Having established that $\mathbf{Y}_{true} = \tilde{\mathbf{A}}^{(v)}\mathbf{Y}$ is the condition for optimal generalization on the learned structure, we now show that satisfying the feature recovery constraint $\mathbf{X} = \tilde{\mathbf{A}}^{(v)}\tilde{\mathbf{X}}^{(v)}$ acts as a sufficient condition to achieve this consistency.

We assume the existence of an ideal linear classifier $\mathbf{W}_c$ such that node embeddings $\mathbf{Z}$ map perfectly to ground truth labels \cite{xing2024less}, denoted as:
\begin{equation}
    \mathbf{Z}\mathbf{W}_c = \mathbf{Y}_{true}
\end{equation}

In our framework, node representations are typically derived from a linear transformation of the input features, \textit{i.e.},
\begin{equation}
    \mathbf{Z} = \mathbf{X}\mathbf{W}_1
\end{equation}

By defining a composite weight matrix $\mathbf{W}_2 = \mathbf{W}_1 \mathbf{W}_c$, we obtain the relationship between the complete feature space and ground truth labels:
\begin{equation}
\mathbf{X}\mathbf{W}_2 = \mathbf{Y}_{true} \label{eq:feat_to_true}
\end{equation}

Next, we view $\tilde{\mathbf{X}}^{(v)}$ as the observed feature subset for the $v$-th view. Under the assumption that the linear semantic mapping $\mathbf{W}_2$ remains invariant across the observed and complete spaces, the proxy label $\mathbf{Y}$ derived from the observed view can be represented as:
\begin{equation}
\tilde{\mathbf{X}}^{(v)}\mathbf{W}_2 = \mathbf{Y} \label{eq:mask_to_proxy}
\end{equation}

Now, starting from the feature recovery condition given in Theorem 1:
\begin{equation}
\mathbf{X} = \tilde{\mathbf{A}}^{(v)} \tilde{\mathbf{X}}^{(v)}
\end{equation}

We multiply both sides by the mapping matrix $\mathbf{W}_2$:
\begin{equation}
\mathbf{X}\mathbf{W}_2 = (\tilde{\mathbf{A}}^{(v)} \tilde{\mathbf{X}}^{(v)}) \mathbf{W}_2 \label{eq:derivation_step}
\end{equation}

Using the associative property of matrix multiplication and substituting Eq.~\eqref{eq:feat_to_true} and Eq.~\eqref{eq:mask_to_proxy} into Eq.~\eqref{eq:derivation_step}, we obtain:
\begin{equation}
\begin{aligned}
    \mathbf{Y}_{true} &= \tilde{\mathbf{A}}^{(v)} (\tilde{\mathbf{X}}^{(v)}\mathbf{W}_2) \\
    &= \tilde{\mathbf{A}}^{(v)} \mathbf{Y}
\end{aligned}
\end{equation}

Consequently, satisfying the structural consistency constraint $\mathbf{X} = \tilde{\mathbf{A}}^{(v)} \tilde{\mathbf{X}}^{(v)}$ in the feature space mathematically implies achieving the optimal generalization condition $\mathbf{Y}_{true} = \tilde{\mathbf{A}}^{(v)} \mathbf{Y}$ in the label space. This concludes the proof.

\end{proof}

\end{document}